\documentclass[letterpaper]{article} % DO NOT CHANGE THIS
\usepackage[preprint]{aaai2027}

\usepackage[hyphens]{url}            % DO NOT CHANGE THIS
\usepackage{graphicx}                % DO NOT CHANGE THIS
\usepackage{natbib}                  % DO NOT CHANGE THIS
\usepackage{caption}                 % DO NOT CHANGE THIS
\usepackage{algorithm}

\usepackage{booktabs}
\usepackage{algpseudocode}

\usepackage{amsmath}
\usepackage{amssymb}

\usepackage{makecell}
\usepackage{multirow}
\graphicspath{{Figures/}}

\title{ProSPECT: Progress-State Consistency for Task Progress Tracking and Error Propagation Control in LLM Agents}

\author{
    Tengda Guo\textsuperscript{\rm 1}\equalcontrib,
    Qingyue Zhang\textsuperscript{\rm 1}\equalcontrib,
    Shuocheng Hei\textsuperscript{\rm 2}\equalcontrib,
    Juntian Huang\textsuperscript{\rm 2},
    Shao-Lun Huang\textsuperscript{\rm 1}\corresponding
}
\affiliations{
    \textsuperscript{\rm 1}Tsinghua University, Beijing, China\\
    \textsuperscript{\rm 2}Sichuan University, Chengdu, China\\
    gtd25@mails.tsinghua.edu.cn
}

\makeatletter
\renewcommand{\addcontentsline}[3]{%
  \addtocontents{#1}{%
    \protect\contentsline{#2}{#3}{\thepage}%
  }%
}
\makeatother

\newcommand{\disableaddcontentsline}{ \let\savedaddcontentsline\addcontentsline \renewcommand{\addcontentsline}[3]{} } \newcommand{\enableaddcontentsline}{ \let\addcontentsline\savedaddcontentsline } 

\begin{document}
\disableaddcontentsline
\maketitle

\begin{abstract}
% [Source section: 00_abstract]
Large language model (LLM)-based agents have demonstrated increasing capability in executing long-horizon tool-interaction tasks.
However, existing agent supervision methods mainly rely on final task outcomes or explicit error detection, limiting their ability to determine whether intermediate actions genuinely advance the task before failures emerge. During execution, irrelevant actions, redundant exploration, and unverified action consequences may consume interaction budgets and allow local deviations to propagate into trajectory-level failures.
To address this challenge, we introduce Task Progress Tracking, which evaluates whether an agent action establishes new task-relevant facts supported by environmental evidence while satisfying task constraints and preserving previously established progress.
We formulate Task Progress Tracking as a consistency verification problem between action semantics and external task states, and propose ProSPECT, a lightweight online framework for progress tracking and error propagation control in LLM agents. 
ProSPECT maintains an external progress state independent of the actor and performs prospective and retrospective consistency verification before and after action execution. It combines rule-based risk screening with a structured LLM verifier to identify state inconsistencies and provides localized feedback to guide the original agent in correcting subsequent behaviors without requiring a dedicated recovery agent or full trajectory replanning.
Furthermore, we construct ProSPECT-Diag, a diagnostic benchmark for task progress assessment and first-error localization. Experiments on WebShop, $\tau^2$-bench, and AppWorld demonstrate that ProSPECT improves long-horizon task execution reliability while introducing limited computational overhead.
% The benchmark and source code are publicly available at \url{https://anonymous.4open.science/r/anonymous-code-7456}.
\end{abstract}

% [Source section: 01_introduction]
\section{Introduction}
\label{sec:introduction}

\begin{figure}[t]
    \centering
    \includegraphics[width=\columnwidth]{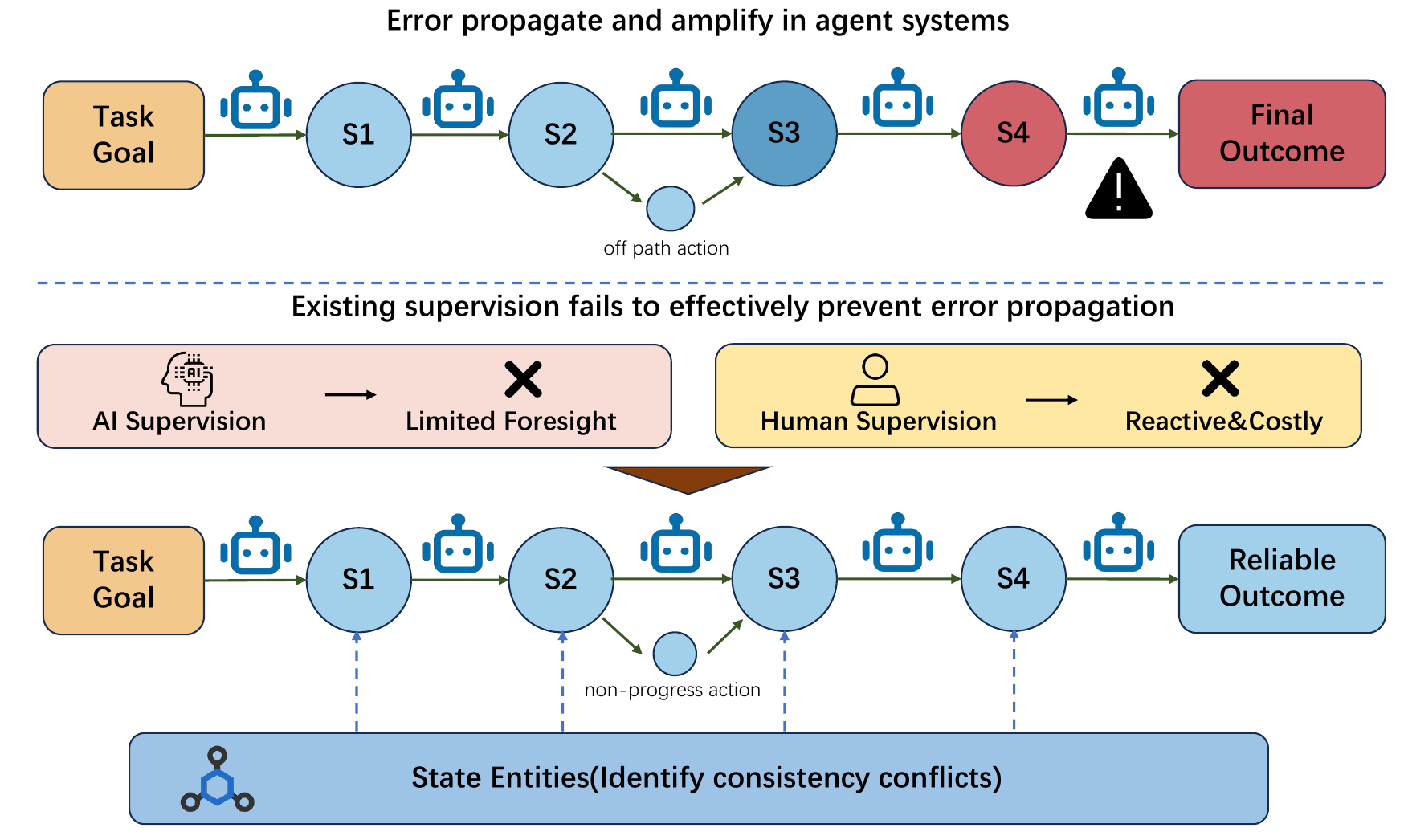}
    \caption{Motivation for progress-state supervision. Task-irrelevant actions or local errors may arise and eventually propagate into task failure, while remaining difficult for both automated and human supervisors to monitor. Explicit state entities enable timely detection of non-progressive behavior and support reliable task completion.}
    \label{fig:single}
    \vspace{-20px}
\end{figure}

With the increasing capability of large language model (LLM)-based agents to execute long-horizon tool-interaction tasks, their internal decision basis and task states remain difficult for external supervisors to directly observe, while the agents themselves can only perform limited modeling of the continuously growing interaction history ~\cite{yao2023react,schick2023toolformer,lu2025toolsandbox}. Under the coexistence of partial observations and long-range dependencies, task progression can therefore become highly unstable. An agent may continuously perform reasoning and operations unrelated to the task objective, or allow local errors to enter subsequent contexts and gradually propagate throughout the trajectory~\cite{zhu2025llm}. Meanwhile, existing task management mechanisms usually identify anomalies only after task failure, execution stagnation, or trajectory completion, rather than providing timely supervision before errors spread~\cite{shinn2023reflexion,huang-etal-2025-critictool,AgentPRM_WWW_xi2026}. Existing evaluation and supervision methods mainly rely on final task success, or post-hoc trajectory analysis~\cite{barres2025tau2bench}, and therefore cannot answer a more fundamental question: whether the current behavior genuinely advances the task. To address this issue, we propose \emph{Task Progress Tracking}, which determines whether an agent action establishes new task-relevant facts supported by environmental evidence while satisfying task constraints and preserving previously achieved progress, as illustrated in Fig.~\ref{fig:single}. This task extends agent evaluation from final outcome assessment to action-level process diagnosis, providing a unified basis for task-state monitoring and error propagation control.

% 0722版本We formulate Task Progress Tracking as a consistency verification problem between action semantics and task states. Specifically, we decompose long-horizon tasks into a set of progress predicates with logical dependencies and maintain task-relevant entities, attributes, relations, and constraints through an external progress state table isolated from the Actor. In this representation, only facts verified by task instructions or observable environmental feedback are maintained. Under this formulation, an action is considered valid progress only when its execution conditions are supported by the current state, its expected effects do not conflict with existing facts and constraints, and it satisfies previously unmet task predicates. Based on this formulation, we further construct a prospective--retrospective consistency verification loop: prospective verification determines whether a candidate action can produce valid progress under the current state, while retrospective verification examines whether the actual environmental feedback realizes the corresponding state transition. Therefore, task supervision no longer relies only on final outcome signals, but provides fine-grained and interpretable process monitoring based on action conditions, state effects, and actual task progress.

In this work, we formulate Task Progress Tracking as a consistency verification problem between action semantics and task states. Specifically, we maintain an external progress state independent of the Actor, which records task-relevant facts verified by task instructions or observable environmental feedback. Under this formulation, an action represents valid progress only when it is consistent with the current state, produces evidence-supported effects, and preserves previously achieved progress. Furthermore, we introduce a prospective-retrospective consistency verification loop: prospective verification determines whether a candidate action is consistent with the current task state before execution, while retrospective verification examines whether the observed environmental feedback realizes the corresponding state transition after execution. Therefore, Task Progress Tracking provides an interpretable mechanism for monitoring action-level progress and identifying deviations before they propagate into later trajectory steps.

Based on this formulation, we propose our framework \textbf{ProSPECT}, a lightweight and low-coupling framework based on \textbf{Pro}gress-\textbf{S}tate consistency for task \textbf{P}rogress tracking and \textbf{E}rror propagation \textbf{C}ontrol in LLM agen\textbf{T}s.
ProSPECT uses the external progress state as a unified interface to connect state maintenance, consistency verification, and feedback generation. Through prospective and retrospective verification before and after action execution, ProSPECT identifies inconsistent behaviors and provides localized prompts based on state evidence to guide the original Actor toward correction. This process suppresses error propagation without introducing an independent recovery agent or requiring full trajectory replanning. Benefiting from the external state interface and consistency-based control mechanism, ProSPECT can be adapted to different Actors and tool-interaction environments with limited additional overhead. To systematically evaluate process-level diagnostic capability, we further construct ProSPECT-Diag, a long-horizon agent diagnostic benchmark for task progress recognition, error attribution, and first-error localization.

The main contributions of this paper are summarized as follows:

\begin{itemize}
    \item We introduce Task Progress Tracking, which extends the supervision objective of long-horizon agents from final task success to action-level process assessment. We characterize valid task progress through the incremental satisfaction of task predicates while preserving existing progress and satisfying task constraints.

    \item We propose ProSPECT, a lightweight task process control framework based on external progress states and action--state consistency. Through prospective--retrospective verification, rule-based risk screening, structured LLM verification, and consistency-residual-driven localized recovery, ProSPECT achieves interpretable and low-cost error propagation control.

    \item We construct ProSPECT-Diag, a long-horizon agent diagnostic benchmark, and systematically evaluate task progress recognition, first-error localization, generalization ability, and additional overhead across multiple tool-interaction environments and Actor models.
\end{itemize}
% [Source section: 02_problem_formulation]
\section{Problem Formulation}

\subsection{Task Progress Tracking}

We represent a long-horizon interaction task as
$G=(\mathcal P_G,\Gamma_G,\mathcal C_G)$, where $\mathcal P_G$
denotes environmentally verifiable progress predicates, and
$\Gamma_G$ and $\mathcal C_G$ encode predicate dependencies and
user constraints. We express both as logical clauses and define
$\Theta_G=\Gamma_G\cup\mathcal C_G$.

Let $K_t$ denote the task-relevant facts verified from task
instructions or observable environmental feedback at step $t$, with
negative facts distinguished from unknown ones. The valid state space
and currently satisfied progress predicates are defined as

\vspace{-15px}
\begin{align}
\mathcal K_G
&=
\{K\mid \operatorname{SAT}(\Theta_G\cup K)\},
\nonumber\\
P_G(K_t)
&=
\{p\in\mathcal P_G\mid \Theta_G\cup K_t\models p\}.
\label{eq:valid_state_progress}
\end{align}

Here, $\mathcal P_G$ includes completed subgoals and verified
knowledge required for subsequent decisions. We denote strict task
progress by $K_t\prec_G K_{t+1}$, which holds if and only if

\vspace{-7px}
\begin{equation}
K_t,K_{t+1}\in\mathcal K_G
\ \land\
P_G(K_t)\subsetneq P_G(K_{t+1}).
\label{eq:strict_progress}
\end{equation}

Thus, progress adds a new task predicate via a state addition, deletion, or update, while preserving previous progress and state validity. This definition
avoids manually designed scalar rewards or state-distance metrics
and permits multiple valid trajectories for completing the same task.

\subsection{Progress-State Consistency}

For action-level verification, we summarize the task-relevant
semantics of action $a_t$ as a progress-state contract
$\Phi_t=\langle Q_t,E_t\rangle$, where $Q_t$ denotes its execution
preconditions and $E_t$ its expected effects. The contract retains
only conditions and consequences relevant to task progress.

Let $\Delta_t=(K_t,K_{t+1})$ denote the observed state transition, where $X\models Y$ means that $X$ satisfies $Y$. We define $\operatorname{Cons}G(a_t,K_t,K{t+1})=1$ if and only if

\vspace{-10px}
\begin{equation}
\Theta_G\cup K_t\models\bigwedge Q_t
\ \land\
\Delta_t\models E_t
\ \land\
K_{t+1}\in\mathcal K_G .
\label{eq:consistency}
\end{equation}

These conditions require that the action preconditions hold, its
expected effects are realized, and the updated state remains valid.
We label the action as \textsc{Advance} when
$\operatorname{Cons}_G=1$ and
$P_G(K_t)\subsetneq P_G(K_{t+1})$, as \textsc{Stagnant} when
$\operatorname{Cons}_G=1$ and
$P_G(K_t)=P_G(K_{t+1})$, and as \textsc{Inconsistent} otherwise.
Thus, valid progress must be both reflected in the task state and
supported by the executed action and environmental evidence, while
valid but non-progressive actions remain distinguishable from
inconsistent ones.
% [Source section: 03_method]
\section{Method}
\label{sec:method}

% \begin{figure*}[t]
%     \centering
%     \includegraphics[width=0.95\textwidth]{framework.pdf}
%     \caption{Overview of the proposed framework.}
%     \label{fig:framework}
% \end{figure*}

\begin{figure*}[t]
    \centering
    \includegraphics[width=\textwidth]{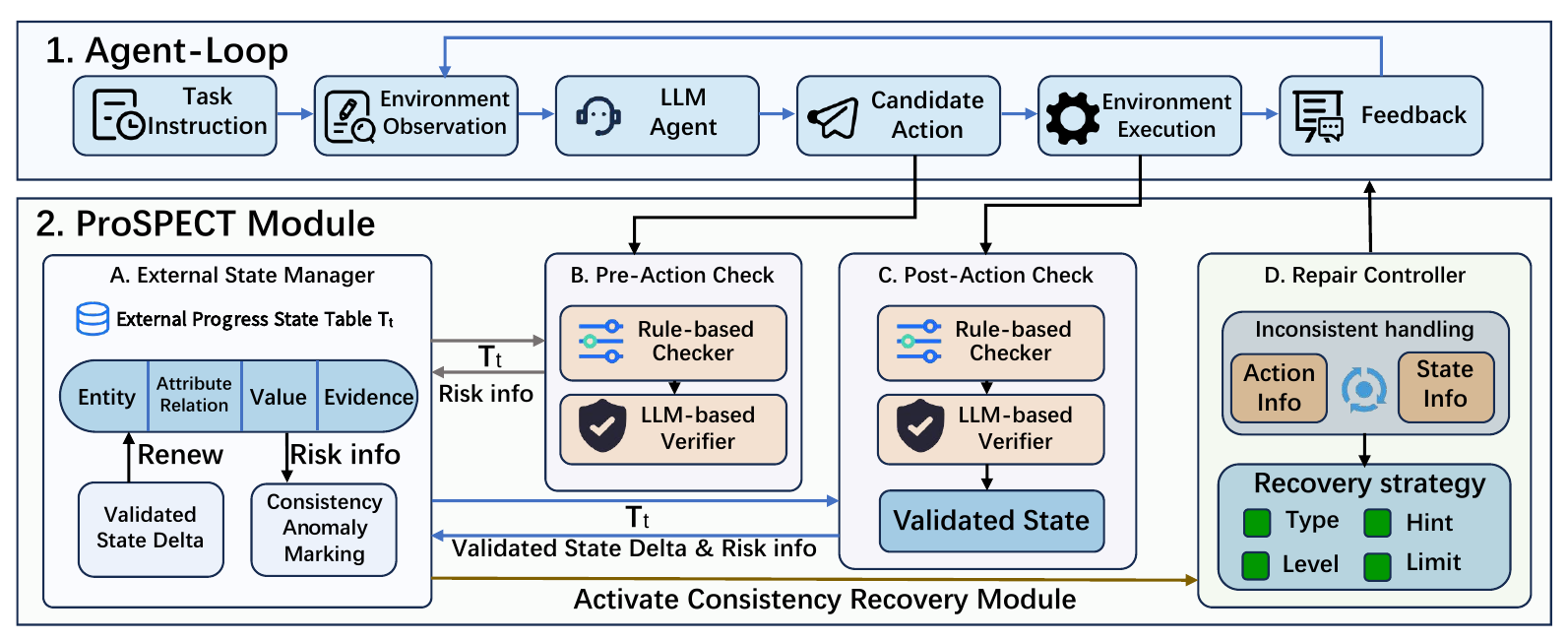}
    \vspace{-15px}
    \caption{\textbf{Overview of ProSPECT.} Operating outside the agent loop, the External State Manager (Module A) maintains evidence-grounded task states. The Pre-Action and Post-Action Checks (Modules B and C) verify candidate actions and their realized effects using hybrid rule--LLM detection. Detected inconsistencies activate the Repair Controller (Module D), which provides localized repair feedback to the original agent.}
    \label{fig:framework}
    \vspace{-10px}
\end{figure*}

\subsection{External Progress State Modeling}
\label{app:state-representation}

\begin{figure}[t]
    \centering
    \includegraphics[width=\columnwidth]{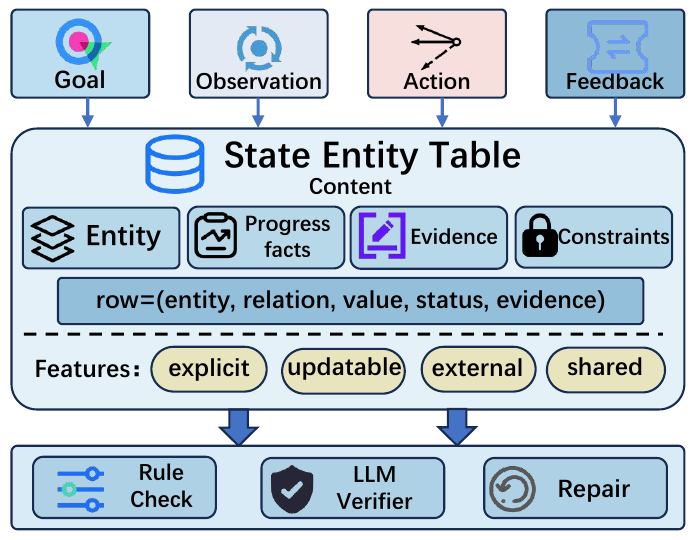}
    \caption{\textbf{State Entity Table.} ProSPECT organizes task-relevant entities, progress facts, supporting evidence, and constraints into explicit, incrementally updatable records. Maintained externally to the actor, the table provides a shared and auditable interface for rule-based checking, LLM-based verification, and localized repair.}
    \label{fig:state_table}
    \vspace{-18px}
\end{figure}

We maintain the external task state in a State Entity Table, illustrated in Fig.~\ref{fig:state_table}. The table represents task-relevant facts derived from task instructions, tool outputs, and environmental feedback as

\vspace{-8px}
\begin{equation}
\mathcal T_t
=
\{(e_i,r_i,v_i,\sigma_i,\xi_i)\}_{i=1}^{N_t},
\label{eq:state_table}
\end{equation}

where $e_i$, $r_i$, and $v_i$ denote an entity, its attribute or
relation, and the corresponding value; $\sigma_i\in
\{\textsc{Verified},\textsc{Unknown},\textsc{Invalid}\}$ indicates
its verification status; and $\xi_i$ records the supporting evidence.
The verified task state is

\vspace{-12px}
\begin{equation}
K_t
=
\{r_i(e_i)=v_i
\mid i\leq N_t,\ \sigma_i=\textsc{Verified}\}.
\label{eq:verified_state}
\end{equation}

At initialization, explicit task entities, required attributes, progress conditions, and constraints are written into the table, with unresolved fields marked as Unknown. After each action, its arguments locate potentially affected records, while observable feedback is serialized into provisional entity--relation--value updates. The post-action checker directly accepts risk-free updates and invokes the LLM verifier only for triggered risks. Consistent updates are committed, whereas detected inconsistencies enter subsequent anomaly handling. The committed facts determine $P_G(K_t)$ and $\ell_t$.

Unlike agent memory or scratchpads, $\mathcal T_t$ is maintained
independently of the actor and is not persistently injected into its
reasoning context. This decoupling prevents actor-generated statements
from being directly treated as environmental facts and avoids altering
the actor's decision distribution. Meanwhile, the structured state
supports efficient entity matching, constraint checking, and risk
screening, while providing auditable evidence for semantic verification.
It therefore serves as a low-coupling interface for subsequent
progress-state consistency detection. Further implementation and reproducibility details are provided in Appendix.

\subsection{Progress-State Consistency Detection}
\label{main:app:state-construction}

Figure~\ref{fig:framework} presents the detection procedure. Following
Eq.~\ref{eq:consistency}, the detector compares each candidate action and
its observed outcome with the verified records in $\mathcal T_t$. For
each supported action type, its schema and task constraints instantiate
a lightweight contract $\Phi_t=\langle Q_t,E_t\rangle$, where $Q_t$
specifies required conditions and $E_t$ specifies observable expected
outcomes.

Before execution, prospective verification checks the action arguments
and $Q_t$ against $K_t$. After execution, the state manager extracts a
provisional update $\widetilde{\Delta\mathcal T}_t$ from $o_{t+1}$, and
retrospective verification checks whether it realizes $E_t$, is
evidence-supported, and preserves state validity before commitment. The
stage inputs are
\begin{align}
x_t^{\mathrm{pre}}
&=(G,\mathcal T_t,a_t),
\nonumber\\
x_t^{\mathrm{post}}
&=(G,\mathcal T_t,a_t,o_{t+1},
\widetilde{\Delta\mathcal T}_t).
\label{eq:detection_input}
\end{align}

Both stages apply rule families that are generic across domains, tasks,
and actors: schema validity, entity grounding, precondition and
constraint satisfaction, transition validity (including repetition),
and evidence conflicts. Environment schemas and task states only bind
these rules, without encoding benchmark labels or actor-specific logic.
To favor recall, the rules flag both explicit violations and weak risk
cues:
\begin{equation}
\mathcal R_t^m=R_m(x_t^m),\qquad
m\in\{\mathrm{pre},\mathrm{post}\}.
\label{eq:risk_generation}
\end{equation}

Only triggered cases invoke the LLM verifier for stricter semantic
judgment:
\begin{equation}
y_t^m=
\begin{cases}
V_\theta(x_t^m,\mathcal R_t^m),
& \mathcal R_t^m\neq\varnothing,\\
y_{\mathrm{pass}}^m,
& \mathcal R_t^m=\varnothing,
\end{cases}
\label{eq:structured_output}
\end{equation}
where $y_{\mathrm{pass}}^m$ is a default consistent certificate and the
structured schema is defined in Eq.~\ref{eq:verifier}. An inconsistency
at either stage enters subsequent anomaly handling; otherwise, the
validated transition is labeled \textsc{Advance} or \textsc{Stagnant}
according to Eqs.~(1)--(3).

These executable schema, state, and evidence checks provide a practical
approximation to Eq.~\ref{eq:consistency}. Conservative rule screening
and selective LLM verification balance detection reliability with
inference cost.

{
\algrenewcommand\algorithmicrequire{\textbf{Input:}}
\algrenewcommand\algorithmicensure{\textbf{Output:}}
\setlength{\textfloatsep}{1pt plus 1pt minus 1pt}
\begin{algorithm}[t]
\caption{\textsc{ProSPECT} Execution Loop}
\label{alg:prospect}
\small
\begin{algorithmic}
\Require Task $G$, actor $\pi$, environment $\mathcal{E}$,
hybrid detector $\mathcal{D}$
\Ensure Trajectory $\tau$ and external state table $\mathcal{T}$

\State $o_0\gets\Call{Reset}{\mathcal{E},G}$;
$\mathcal{T}_0\gets\Call{InitializeTable}{G,o_0}$
\State $\tau_0\gets(o_0)$; $h_0\gets\varnothing$

\For{$t=0,\ldots,T_{\max}-1$}
    \Repeat
        \State $a_t\sim\pi(\cdot\mid\tau_t\oplus h_t)$
        \State $y_t^{\mathrm{pre}}
        \gets\mathcal{D}^{\mathrm{pre}}(G,\mathcal{T}_t,a_t)$
        \State $h_t\gets
        \Call{ConsistencyFeedback}{y_t^{\mathrm{pre}},\mathcal{T}_t}$
    \Until{$y_t^{\mathrm{pre}}$ is consistent or max retries}

    \State $o_{t+1}\gets\Call{Execute}{\mathcal{E},a_t}$
    \State $\widetilde{\Delta\mathcal{T}}_t\gets
    \Call{ExtractStateDelta}{\mathcal{T}_t,a_t,o_{t+1}}$

    \State $(y_t^{\mathrm{post}},\ell_t)\gets
    \mathcal{D}^{\mathrm{post}}
    (G,\mathcal{T}_t,a_t,o_{t+1},
    \widetilde{\Delta\mathcal{T}}_t)$

    \State $\mathcal{T}_{t+1}\gets
    \Call{CommitDelta}
    {\mathcal{T}_t,\widetilde{\Delta\mathcal{T}}_t,
    y_t^{\mathrm{post}}}$

    \State $h_{t+1}\gets
    \Call{ConsistencyFeedback}
    {y_t^{\mathrm{post}},\mathcal{T}_{t+1}}$

    \State $\tau_{t+1}\gets
    \tau_t\oplus(a_t,o_{t+1},\ell_t)$

    \If{\Call{Completed}{$G,\mathcal{T}_{t+1}$}}
        \State \textbf{break}
    \EndIf
\EndFor
\State \Return $(\tau,\mathcal{T})$
\end{algorithmic}
\end{algorithm}
}

\subsection{Structured Progress-State Verifier}
\label{main:app:hybrid-verification}

This module implements the LLM verifier invoked by the hybrid detector
above. General-purpose LLMs can judge implicit semantics, but their
free-form outputs do not reliably follow complex schemas, making them
difficult to use directly for state commitment and anomaly handling
\cite{scholak2021picard,geng2023grammar}. We therefore adapt Qwen3-8B
to the fixed input and output formats required by ProSPECT.

For each rule-triggered case, we serialize the task instruction,
relevant records from $\mathcal T_t$, the candidate action, and the
triggered risks into a unified prompt. Post-action cases additionally
include the environmental feedback and provisional state update. The
verifier returns
\begin{equation}
\hat y_t^m
=
\left(
\hat c_t^m,
\hat z_t^m,
\hat{\mathcal A}_t^m,
\hat\Xi_t^m,
\hat\Delta_t^m
\right),
\label{eq:verifier}
\end{equation}
containing the consistency decision, risk type, affected entities,
supporting evidence, and detected discrepancy. These fixed fields are
passed to subsequent state commitment and anomaly handling; the
verifier itself performs only consistency verification.

We construct approximately $10{,}000$ training instances from ALFWorld~\cite{shridharalfworld}
and ToolBench~\cite{qin2023toolllm} trajectories using the same serialization template as at
inference. A stronger teacher model first generates the structured
certificates, which are checked against rule results, observable
environmental evidence, and human review. We then fine-tune Qwen3-8B
with LoRA using the standard autoregressive objective. This adaptation
teaches the verifier to follow the ProSPECT certificate schema while
judging triggered risks. At inference, only rule-triggered cases are
sent to the verifier, avoiding unnecessary LLM calls on routine
transitions.

\subsection{Progress-guided Error Propagation Control}
\label{main:app:update-recovery}

The External Progress State Table allows ProSPECT to repair the
specific entities involved in an inconsistency rather than issuing a
generic critique. The repair controller combines the detected risk
type, affected entities or arguments, supporting evidence, and their
relevant table records into a compact hint. The hint states what is
inconsistent, which verified condition should hold, and what the actor
should revise or check next. It neither exposes the full table nor
generates an independent recovery plan.

Repair depends on when the risk is detected. For pre-action risks, such
as missing prerequisites, unsupported arguments, or constraint
conflicts, the candidate action is rejected before execution. The hint
is appended to the actor context, and the same actor
regenerates the candidate action. This preventive path blocks weak
risks before they cause environment changes. For post-action risks,
such as unrealized effects, contradictory feedback, or unsupported
state updates, the true feedback is preserved and questionable updates
are withheld from the table. The next actor decision receives the
affected entities, verified evidence, and correction target, enabling
local verification, compensation, or replanning. Valid
\textsc{Stagnant} actions proceed without intervention.

This stage-specific design uses pre-action repair for early warning and
post-action repair for higher-consequence execution failures. It turns
structured diagnoses into targeted feedback without updating actor
parameters, rolling back the full trajectory, or introducing a separate
recovery agent. Representative pre-action, post-action, and record-level state-update
traces are provided in Appendix.
% [Source section: 04_benchmark]
% \vspace{-5px}
\section{ProSPECT-Diag: A Progress-State Consistency Diagnostic Benchmark}
%\section{ProSPECT-Diag Benchmark}
\label{sec:benchmark}

\subsection{Motivation and Construction}
\label{subsec:bmk_motivation}

Most agent evaluations rely on task outcomes or post-hoc trajectory
scores, collapsing heterogeneous process failures into a single
success signal~\citep{yao2022webshop,barres2025tau2bench,
trivedi2024appworld}. Existing process evaluators primarily categorize
tool-use errors, estimate step-level rewards, or assess user-perceived
progress~\citep{huang-etal-2025-critictool,liu2025istar,kumar2024score,
chong2026ted}, but do not jointly determine whether an action is
consistent with the external progress state, whether it advances the
task, and which state-level factor causes the first deviation. We
therefore construct {ProSPECT-Diag}, a state-grounded diagnostic
benchmark for action-level progress classification, structured error
attribution, paired counterfactual robustness, and first-error
localization. ProSPECT-Diag complements end-to-end task evaluation with
fine-grained process diagnosis.

\begin{figure}[t]
\centering
\includegraphics[width=\linewidth]{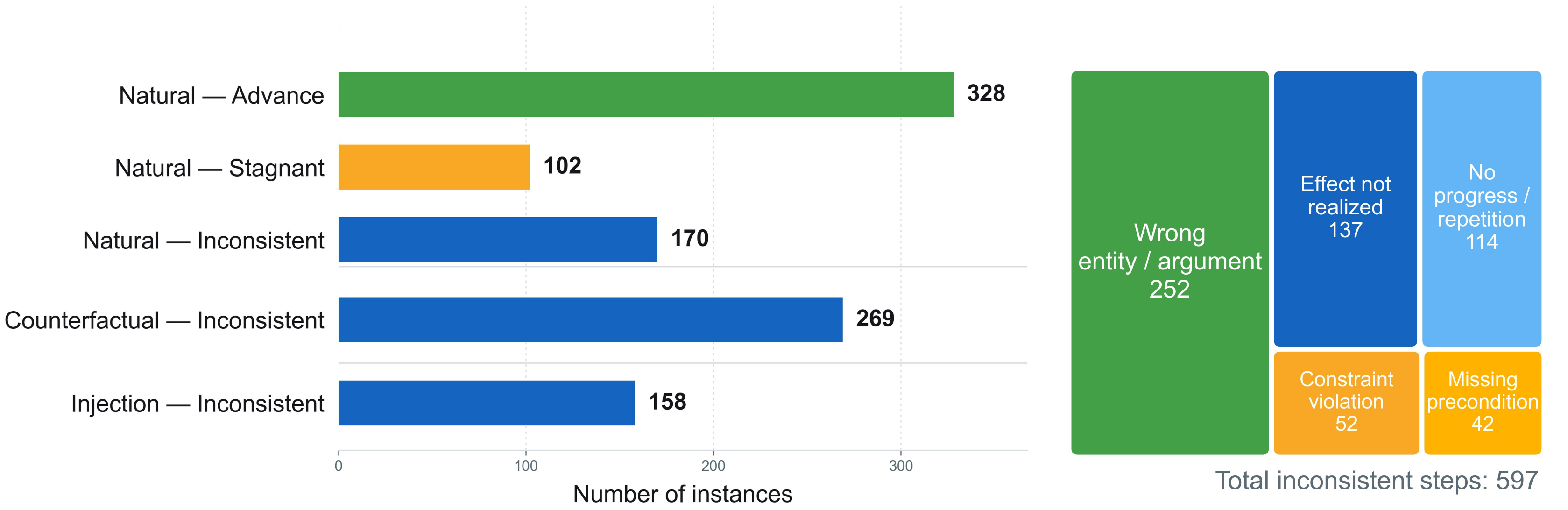}
\caption{Composition of ProSPECT-Diag. (a) Instance flow from natural, counterfactual, and injection sources to the three progress labels. (b) Distribution of error categories among inconsistent instances.}
\label{fig:bmk_overview}
\vspace{-12px}
\end{figure}

We execute a unified ReAct-style actor~\citep{yao2023react} across all official domains of WebShop~\citep{yao2022webshop},
$\tau^2$-bench~\citep{barres2025tau2bench}, and
AppWorld~\citep{trivedi2024appworld}, and derive action-level instances
from the environment rollouts. Each instance follows the
stage-specific schema in Eq.~\ref{eq:detection_input}: pre-execution
instances contain the task, current progress state, and candidate
action, whereas post-execution instances additionally contain
environmental feedback and the provisional state update. Models predict
{Advance}, {Stagnant}, or {Inconsistent}; inconsistent
instances are further attributed to missing preconditions, wrong
entities or arguments, constraint violations, unproductive repetition,
or unrealized effects. {Natural} instances preserve authentic
decision points. {Counterfactual} instances minimally alter one
consistency-determining factor of a consistent natural source and retain source--variant pairs for paired evaluation.
{Injection} instances programmatically cover long-tail error
types not sufficiently represented in natural rollouts. Complete failed
trajectories are retained for identifying the earliest
inconsistent step $t_{\mathrm{first}}$. Candidate annotations are
generated by a strong model, checked against deterministic rules and
environmental evidence, and manually verified before release. The two reviewing models achieved 93.4\% exact agreement before expert
adjudication.

% ---- Figure 2: statistics-as-infographic (replaces the statistics table) ----

\subsection{Statistics and Analysis}
\label{subsec:bmk_stats}

ProSPECT-Diag contains {1{,}027} action-level instances from
284 trajectories derived from the complete official task pools of
WebShop, $\tau^2$-bench, and AppWorld, with an average trajectory
length of 14.7 steps. The label distribution is
31.9\% {Advance}, 9.9\% {Stagnant}, and
58.1\% {Inconsistent}. As shown in
Fig.~\ref{fig:bmk_overview}, natural instances contain all three
labels, whereas counterfactual and injection instances intentionally
concentrate on challenging inconsistencies. Among the 597 inconsistent
instances, wrong-entity/argument and unrealized-effect errors are the
most frequent, covering the major
pre- and post-execution failures targeted by our two-stage verification.
The benchmark includes 227 pre-execution and 800 post-execution
instances, with 60 failed trajectories (541 steps) retained for
first-error localization. Since the counterfactual and injection
partitions are mono-labeled, they are evaluated using dedicated
robustness metrics; a counterfactual pair is counted as correct only
when both its natural source and edited variant are predicted correctly.
% [Source section: 05_experiments]
\section{Experiments}
\label{sec:Experiments}

\subsection{Experimental Setup}

We evaluate ProSPECT on WebShop~\cite{yao2022webshop},
$\tau^2$-bench~\cite{barres2025tau2bench}, and
AppWorld~\cite{trivedi2024appworld}, covering long-horizon web
interaction, dual-control tool use, and cross-application state
dependencies. Following official protocols, we report Score and SR on
WebShop; domain-wise and overall Pass$^1$ on $\tau^2$-bench; and TGC
and SGC under the Normal and Challenge settings of AppWorld. Unless otherwise specified, all methods use Qwen3-8B~\cite{yang2025qwen3} as the Actor;
ProSPECT uses a LoRA-tuned Qwen3-8B verifier~\cite{hu2022lora}, while baselines requiring
an external auxiliary model uniformly use DeepSeek-V4-Pro~\cite{deepseek2026v4}. We compare
against Base Agent~\cite{yao2023react}, Budget-Matched
Retry~\cite{yao2024taubench}, Reflexion~\cite{shinn2023reflexion},
ADaPT~\cite{prasad2024adapt}, LATS~\cite{zhou2024lats},
AutoGuide~\cite{fu2024autoguide}, Online LLM
Critic~\cite{kim2023rci}, Critic + Rollback~\cite{li2025garollback},
and Progress-Score Verifier~\cite{AgentPRM_WWW_xi2026}. All evaluations
follow the official interaction limits and evaluation rounds.
Fine-grained process-control and efficiency analyses use WebShop,
while task-level ablations additionally include $\tau^2$-bench.
Additional model, baseline, and metric details are provided in
Appendix.

\subsection{Main Results and Process-Level Analysis}

\begin{table*}[t]
\centering
\small
\setlength{\tabcolsep}{4.5pt}
\caption{
End-to-end task performance with Qwen3-8B as the actor.
We report Score and SR on WebShop, domain-wise and overall Pass$^1$
on $\tau^2$-bench, and TGC and SGC under the Normal and Challenge
settings of AppWorld.
}
\label{tab:baseline_main}
\resizebox{\textwidth}{!}{
\begin{tabular}{lcccccccccc}
\toprule
\multirow{3}{*}{\textbf{Method}}
& \multicolumn{2}{c}{\textbf{WebShop}}
& \multicolumn{4}{c}{$\boldsymbol{\tau^2}$\textbf{-bench}}
& \multicolumn{4}{c}{\textbf{AppWorld}} \\
\cmidrule(lr){2-3}
\cmidrule(lr){4-7}
\cmidrule(lr){8-11}

& \multicolumn{2}{c}{\textbf{Overall}}
& \textbf{Retail}
& \textbf{Airline}
& \textbf{Telecom}
& \textbf{Overall}
& \multicolumn{2}{c}{\textbf{Normal}}
& \multicolumn{2}{c}{\textbf{Challenge}} \\
\cmidrule(lr){2-3}
\cmidrule(lr){4-7}
\cmidrule(lr){8-9}
\cmidrule(lr){10-11}

& \textbf{Score} $\uparrow$
& \textbf{SR} $\uparrow$
& \textbf{Pass$^1$} $\uparrow$
& \textbf{Pass$^1$} $\uparrow$
& \textbf{Pass$^1$} $\uparrow$
& \textbf{Pass$^1$} $\uparrow$
& \textbf{TGC} $\uparrow$
& \textbf{SGC} $\uparrow$
& \textbf{TGC} $\uparrow$
& \textbf{SGC} $\uparrow$ \\
\midrule

Base Agent
& 34.17 & 19.8\% & 28.07\% & 28.00\% & 20.18\% & 24.82\% & 10.71\% & 3.57\% & 4.08\% & 1.44\% \\

Budget-Matched Retry
& 49.38 & 26.2\% & 29.82\% & 30.00\% & 21.05\% & 26.26\% & 13.10\% & 5.36\% & 4.56\% & 1.44\% \\

Reflexion
& 52.24 & 33.8\% & 30.70\% & 30.00\% & 21.93\% & 26.98\% & 13.69\% & 7.14\% & 4.80\% & 2.16\% \\

% PLACEHOLDER ONLY:
% WebShop SR = 176/500.
% Tau2 counts = 35/114, 16/50, 26/114; Overall = 77/278.
% AppWorld counts = 25/168, 4/56, 22/417, 3/139.
ADaPT
& 55.86 & 35.2\% & 30.70\% & 32.00\% & 22.81\% & 27.70\% & 14.88\% & 7.14\% & 5.28\% & 2.16\% \\

Online LLM Critic
& 58.50 & 36.4\% & 31.58\% & 32.00\% & 23.68\% & 28.42\% & 14.29\% & 8.93\% & 5.04\% & 2.88\% \\

% PLACEHOLDER ONLY:
% WebShop SR = 207/500.
% Tau2 counts = 38/114, 17/50, 29/114; Overall = 84/278.
% AppWorld counts = 30/168, 5/56, 26/417, 3/139.
LATS
& 63.40 & 41.4\% & 33.33\% & 34.00\% & 25.44\% & 30.22\% & 17.86\% & 8.93\% & 6.24\% & 2.16\% \\

Critic + Rollback
& 67.75 & 42.6\% & 31.58\% & 32.00\% & 22.81\% & 28.06\% & 17.26\% & 5.36\% & 7.43\% & 2.16\% \\

% PLACEHOLDER ONLY:
% WebShop SR = 235/500.
% Tau2 counts = 41/114, 17/50, 30/114; Overall = 88/278.
% AppWorld counts = 36/168, 6/56, 29/417, 3/139.
AutoGuide
& 69.20 & 47.0\% & 35.96\% & 34.00\% & 26.32\% & 31.65\% & 21.43\% & 10.71\% & 6.95\% & 2.16\% \\

\textbf{Ours}
& \textbf{72.97} & \textbf{52.0\%}
& \textbf{39.47\%} & \textbf{36.00\%}
& \textbf{27.19\%} & \textbf{33.81\%}
& \textbf{23.21\%} & \textbf{12.50\%}
& \textbf{8.15\%} & \textbf{2.88\%} \\

\bottomrule
\end{tabular}
}
\end{table*}

% Progress-Score Verifier & 61.38 & 39.8\% & 33.33\% & 34.00\% & 24.56\% & 29.86\% & 18.45\% & 10.71\% & 6.00\% & 2.88\% \\

\begin{table*}[t]
\centering
\small
\setlength{\tabcolsep}{7pt}
\caption{
Process-level error detection and propagation control on WebShop.
Metrics evaluate violation recognition, first-error localization,
detection delay in steps, error containment, recovery success, and
false intervention.
}
\label{tab:process_control}
\resizebox{\textwidth}{!}{
\begin{tabular}{lcccccc}
\toprule
\multirow{2}{*}{\textbf{Method}}
& \multicolumn{3}{c}{\textbf{Progress Detection}}
& \multicolumn{3}{c}{\textbf{Propagation Control}} \\
\cmidrule(lr){2-4}
\cmidrule(lr){5-7}
& \textbf{Violation F1} $\uparrow$
& \textbf{FirstErrAcc} $\uparrow$
& \textbf{Detection Delay} $\downarrow$
& \textbf{Containment Rate} $\uparrow$
& \textbf{Recovery SR} $\uparrow$
& \textbf{False Intervention} $\downarrow$ \\
\midrule
Reflexion       & 73.64\%& 31.67\%& 1.521& 73.79\%& 51.64\%& 16.47\%\\
Critic + Rollback       & 75.04\%& 38.33\%& 1.259& 77.56\%& 55.89\%& 18.95\%\\
Progress-Score Verifier & 69.45\%& 46.67\%& 2.481& 68.64\%& 53.51\%& 15.32\%\\
\textbf{Ours}           & \textbf{76.97\%} & \textbf{61.67\%}& \textbf{0.948}& \textbf{84.91\%} & \textbf{60.91\%}& \textbf{12.03\%}\\
\bottomrule
\end{tabular}
}
\vspace{-5px}
\end{table*} 

As shown in Table~\ref{tab:baseline_main}, ProSPECT achieves the best
aggregate performance across WebShop, $\tau^2$-bench, and AppWorld,
with consistent gains in web interaction, dual-control tool use, and
cross-application tasks. This cross-environment improvement indicates
that progress-state supervision generalizes beyond a specific
interaction structure. Compared with retry, reflection, planning, and
online critique methods, ProSPECT provides action-level intervention
through localized consistency feedback rather than relying primarily
on repeated execution or global trajectory revision. Its advantage over
scalar progress verification further shows that explicitly tracking
affected entities, task constraints, and realized state changes provides
more informative supervision for long-horizon decision making.

Table~\ref{tab:process_control} further confirms that the task-level
improvements arise from more effective process control. ProSPECT
achieves the highest violation F1 and first-error localization accuracy,
the shortest detection delay, and the strongest containment and
recovery performance, while producing the fewest false interventions.
These results demonstrate the complementary value of prospective and
retrospective verification: pre-action checking prevents invalid
decisions from affecting the environment, whereas post-action checking
detects unrealized or unsupported outcomes before they are used in
subsequent decisions. Together, the two stages improve both the
timeliness of error detection and the effectiveness of downstream
recovery.

\vspace{-5px}
\subsection{Ablation Study}

Table~\ref{tab:component_ablation} isolates the contribution of each
ProSPECT component. Removing either the pre- or post-action check
consistently reduces task success and process-control quality, showing
that preventing invalid actions before execution and verifying realized
effects afterward address complementary failure modes. The rule-only
variant suffers from limited semantic discrimination, whereas the
LLM-only variant improves detection but produces more false
interventions. Their combination achieves a better balance between
broad risk coverage and reliable decisions. Verifier fine-tuning
improves violation detection, first-error localization, detection
timeliness, and intervention precision. Removing state information
from recovery leaves all detection metrics unchanged, but degrades
containment, recovery, and final task performance. This result shows
that the external state is not merely a detection input; it is essential
for converting a correct diagnosis into targeted and effective
corrective feedback.

\begin{table*}[t]
\centering
\small
\setlength{\tabcolsep}{5.5pt}
\caption{
Component ablation on WebShop and $\tau^2$-bench, covering
pre- and post-execution checks, hybrid rule--LLM verification,
verifier fine-tuning, and state-guided recovery.
Task performance is evaluated on both benchmarks, while process-level
metrics are evaluated on WebShop.
}
\label{tab:component_ablation}

\resizebox{\textwidth}{!}{
\begin{tabular}{lcccccccc}
\toprule
\multirow{3}{*}{\textbf{Variant}}
& \multicolumn{2}{c}{\textbf{Task Performance}}
& \multicolumn{3}{c}{\textbf{Progress Detection}}
& \multicolumn{3}{c}{\textbf{Propagation Control}} \\
\cmidrule(lr){2-3}
\cmidrule(lr){4-6}
\cmidrule(lr){7-9}

& \textbf{WebShop}
& $\boldsymbol{\tau^2}$\textbf{-bench}
& \multicolumn{3}{c}{\textbf{WebShop}}
& \multicolumn{3}{c}{\textbf{WebShop}} \\
\cmidrule(lr){2-2}
\cmidrule(lr){3-3}
\cmidrule(lr){4-6}
\cmidrule(lr){7-9}

& \textbf{SR} $\uparrow$
& \textbf{Pass$^1$} $\uparrow$
& \textbf{Violation F1} $\uparrow$
& \textbf{FirstErrAcc} $\uparrow$
& \textbf{Det. Delay} $\downarrow$
& \textbf{Containment} $\uparrow$
& \textbf{Recovery SR} $\uparrow$
& \textbf{False Intervention} $\downarrow$ \\
\midrule

% WebShop: 260/500; tau2-bench: 94/278; FirstErrAcc: 37/60.
\textbf{Full Model}
& \textbf{52.0\%} & \textbf{33.81\%} & \textbf{76.97\%} & \textbf{61.67\%}
& \textbf{0.948} & \textbf{84.91\%} & \textbf{60.91\%} & \textbf{12.03\%} \\

% WebShop: 230/500; tau2-bench: 87/278; FirstErrAcc: 28/60.
w/o Pre-check
& 46.0\% & 31.29\% & 68.12\% & 46.67\% & 1.684 & 74.83\% & 52.47\% & 13.86\% \\

% WebShop: 227/500; tau2-bench: 86/278; FirstErrAcc: 30/60.
w/o Post-check
& 45.4\% & 30.94\% & 70.85\% & 50.00\% & 1.432 & 76.94\% & 50.88\% & 15.21\% \\

% WebShop: 219/500; tau2-bench: 84/278; FirstErrAcc: 25/60.
Rule-only Verifier
& 43.8\% & 30.22\% & 64.88\% & 41.67\% & 1.742 & 70.36\% & 49.73\% & 14.62\% \\

% WebShop: 241/500; tau2-bench: 89/278; FirstErrAcc: 33/60.
LLM-only Verifier
& 48.2\% & 32.01\% & 72.14\% & 55.00\% & 1.173 & 79.28\% & 56.42\% & 18.37\% \\

% Detection module is unchanged; only state-guided recovery is removed.
% WebShop: 222/500; tau2-bench: 83/278; FirstErrAcc: 37/60.
w/o State in Recovery
& 44.4\% & 29.86\% & \textbf{76.97\%} & \textbf{61.67\%}
& \textbf{0.948} & 72.41\% & 49.12\% & \textbf{12.03\%} \\

% WebShop: 234/500; tau2-bench: 85/278; FirstErrAcc: 29/60.
w/o Verifier SFT
& 46.8\% & 30.58\% & 70.63\% & 48.33\% & 1.397 & 77.18\% & 54.06\% & 16.49\% \\

\bottomrule
\end{tabular}
}
\end{table*}

\vspace{-2px}
\subsection{ProSPECT-Diag Evaluation}

Table~\ref{tab:bmk_results} evaluates fine-grained diagnostic
capabilities beyond end-task success on the held-out ProSPECT-Diag.
ProSPECT achieves the best overall performance and leads across
natural, counterfactual, and injection splits, showing reliable
diagnosis on authentic decision points and controlled hard cases.
Its gains in counterfactual accuracy and paired robustness indicate
stronger sensitivity to minimal consistency-determining state changes,
rather than relying mainly on surface-level trajectory patterns.
ProSPECT improves inconsistency recall, error attribution, and
first-error localization, demonstrating that explicit progress-state
modeling supports not only action-level progress classification, but
also identification of which state factor caused a trajectory to
deviate and where the deviation first occurred.

\begin{table*}[t]
\centering
\caption{
Diagnostic evaluation on ProSPECT-Diag. Overall denotes three-class Macro-F1; Natural, CF, and Injection report
split-wise accuracy; PRA requires correct predictions for both members
of each natural--counterfactual pair; Incons.\ Recall measures recall
on inconsistent instances; Attribution reports error-type Macro-F1;
and First Error evaluates first-error localization.
Results are averaged across environments, then across seeds.
}
\label{tab:bmk_results}
\resizebox{\textwidth}{!}{%
\begin{tabular}{lcccccccc}
\toprule
Method & Overall F1& Natural Acc & CF Acc & Injection Acc & PRA$\uparrow$ & Incons. Recall & Attribution & First Error \\
\midrule
Reflexion & 52.46 & 56.07 & 68.51 & 52.80 & 53.16 & 73.21 & 60.30 & 61.67 \\
Online LLM Critic & 52.41 & 56.88 & 67.77 & 57.58 & 57.13 & 69.89 & 57.62 & 60.00 \\
Progress-Score Verifier & 42.04 & 51.85 & 46.77 & 47.51 & 34.30 & 54.29 & 48.24 & 70.00 \\
LLM Judge (DeepSeek-V4-Pro) & 53.50 & 74.55 & 52.94 & 63.01 & 43.61 & 68.81 & 66.61 & 73.33 \\
\textbf{Ours} & \textbf{61.58} & \textbf{77.05} & \textbf{74.37} & \textbf{66.72} & \textbf{65.63} & \textbf{74.80} & \textbf{72.52} & \textbf{78.33} \\
\bottomrule
\end{tabular}}
\end{table*}

\vspace{-6px}
\subsection{Generalization and Efficiency Analysis}
\vspace{-2px}

\begin{figure}[t]
\centering

% ================= Left: performance--cost figure =================
\begin{minipage}[t]{0.48\linewidth}
    \centering
    \vspace{0pt}

    \includegraphics[
        width=\linewidth,
        height=3.15cm,
        keepaspectratio
    ]{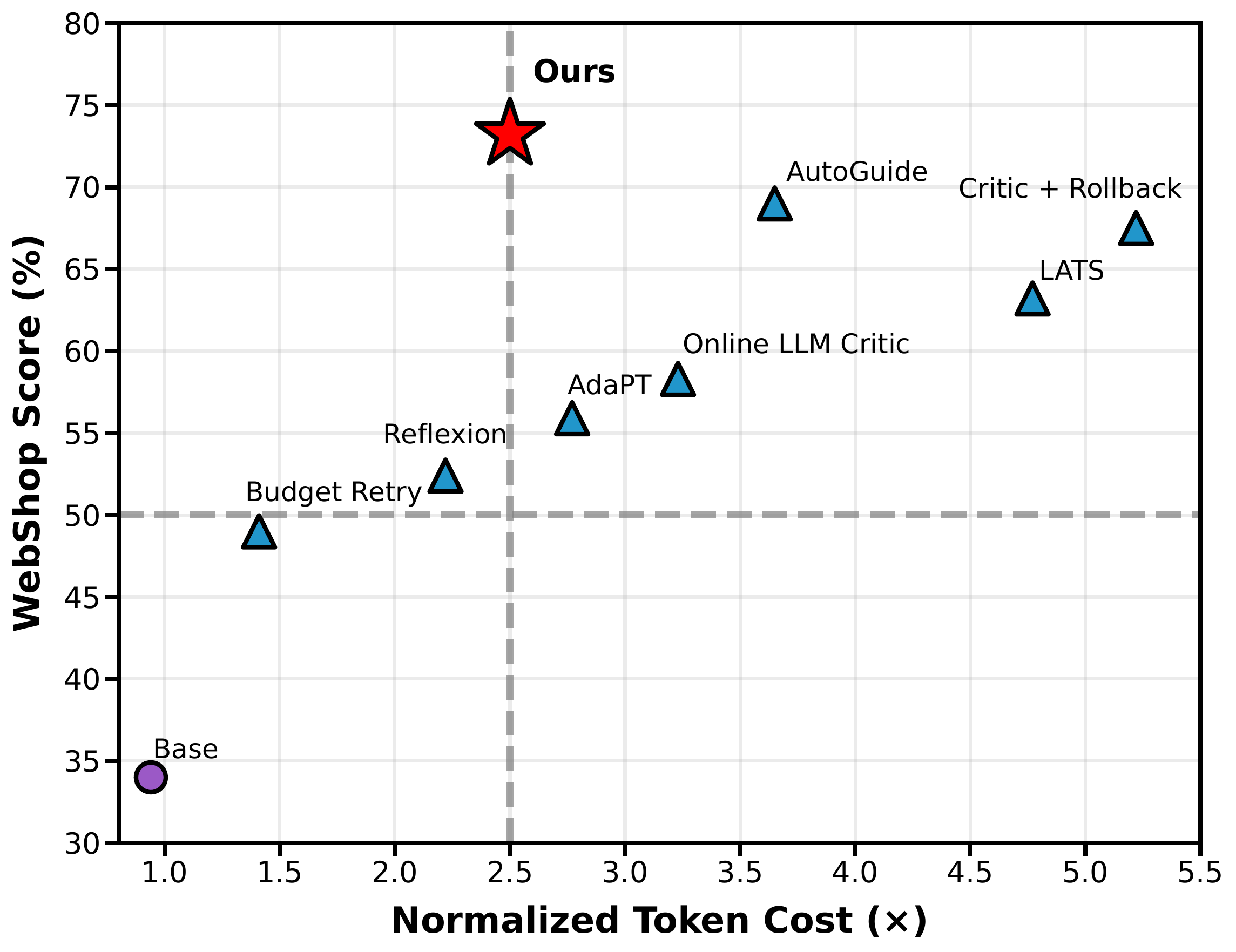}

    \vspace{0.25em}
    {\scriptsize\textbf{(a)} Performance--cost trade-off.}
\end{minipage}
\hfill
% ================= Right: runtime table =================
\begin{minipage}[t]{0.48\linewidth}
    \centering
    \vspace{0pt}
    \scriptsize
    \setlength{\tabcolsep}{3pt}
    \renewcommand{\arraystretch}{1.12}

    \begin{tabular}{@{}lc@{}}
        \toprule
        \textbf{Component}
        & \shortstack{\textbf{Time}\textbf{(\%)}} \\
        \midrule
        Base agent           & 100.00\% \\
        State update         & 2.16\% \\
        Rule-based checks    & 0.07\% \\
        LLM verification     & 30.42\% \\
        Recovery
                             & 1.15\% \\
        \midrule
        % \textbf{Added overhead}
        %                      & \textbf{33.80\%} \\
        \textbf{Total runtime}
                             & \textbf{133.80\%} \\
        \bottomrule
    \end{tabular}

    \vspace{0.25em}
    {\scriptsize\textbf{(b)} Runtime breakdown.}
\end{minipage}

\caption{
Efficiency analysis on WebShop.
\textbf{(a)} Task Score versus normalized LLM token usage. 
\textbf{(b)} Component runtime relative to the base-agent runtime.
}
\label{fig:efficiency_analysis}
\vspace{-10px}
\end{figure}

Table~\ref{tab:cross_actor_generalization} shows that ProSPECT
consistently improves Qwen3-8B, Llama-3.1-8B-Instruct~\cite{grattafiori2024llama3}, and
DeepSeek-V4-Pro under the same verifier and control configuration.
The gains persist across actors with different base
performance, including the stronger DeepSeek-V4-Pro, indicating that
the external progress-state interface is not specific to a particular
actor backbone or capability level. Figure~\ref{fig:efficiency_analysis}
further shows that these improvements are achieved with a favorable
performance--cost trade-off. Rule-based screening processes routine
transitions without LLM calls, while semantic verification is reserved
for triggered risks. This selective design concentrates computation on
uncertain decisions and improves task performance with controlled token
and runtime overhead, without repeated full-trajectory execution.

\begin{table}[t]
\centering
\small
\setlength{\tabcolsep}{4.2pt}
\caption{
Cross-actor generalization on WebShop.
$\mathrm{RER}=\Delta\mathrm{SR}/(1-\mathrm{SR}_{\mathrm{base}})$
denotes relative error reduction.
}
\label{tab:cross_actor_generalization}
\resizebox{\columnwidth}{!}{
\begin{tabular}{lcccc}
\toprule
\textbf{Actor Model}
& \textbf{Base SR} $\uparrow$
& \textbf{+ Ours SR} $\uparrow$
& \textbf{$\Delta$SR} $\uparrow$
& \textbf{RER} $\uparrow$ \\
\midrule

Qwen3-8B
& 19.80\%& 52.00\%& +32.20& 40.15\%\\

Llama-3.1-8B-Instruct
& 14.40\%& 41.20\%& +26.80& 31.31\%\\

DeepSeek-V4-Pro
& 63.60\%& 77.40\%& +13.80& 37.91\%\\

\bottomrule
\end{tabular}
}
\vspace{-10px}
\end{table}

% \begin{table}[t]
% \centering
% \caption{Per-dataset progress Macro-F1 on ProSPECT-Diag. Tau2 Telecom is excluded (no real controller export).}
% \label{tab:bmk_per_dataset}
% \resizebox{\columnwidth}{!}{%
% \begin{tabular}{lccccc}
% \toprule
% Method & WebShop & Tau2-Airline & Tau2-Retail & Tau2-Telecom & AppWorld \\
% \midrule
% Reflexion Self-Critique & 65.69 & 64.03 & 65.30 & -- & 56.64 \\
% Online LLM Critic & 68.43 & 63.09 & 66.44 & -- & 55.49 \\
% Progress-Score Verifier & 36.38 & 52.70 & 61.90 & -- & 43.42 \\
% LLM Judge Strong & 78.59 & 68.13 & 77.23 & -- & 75.50 \\
% \textbf{Ours: Rule $\rightarrow$ Progress Verifier} & \textbf{89.33} & 61.12 & 58.65 & -- & \textbf{87.33} \\
% \bottomrule
% \end{tabular}}
% \end{table}
% [Source section: 06_related_work]
\vspace{-3px}
\section{Related Work}
\label{sec:related-work}

Prior work related to ProSPECT spans agent progress modeling and error detection and recovery. Environment-grounded evaluations verify task completion through rewards, milestones, database states, or shared-environment changes, including WebShop, ToolSandbox, AppWorld, $\tau$-bench, and $\tau^2$-bench \cite{yao2022webshop,lu2025toolsandbox,trivedi2024appworld,yao2024taubench,barres2025tau2bench}, whereas process-oriented methods expose action trajectories or estimate step-level progress and success promise \cite{yao2023react,AgentPRM_WWW_xi2026}. Agent error handling further ranges from episode-level reflection and retry, such as RCI and Reflexion \cite{kim2023rci,shinn2023reflexion}, to step-level diagnosis and correction, including STeCa and AgentDebug \cite{wang2025steca,zhu2025llm}; recent false-success analyses also reveal the limitations of trajectory-only evaluation \cite{advani2026falsesuccess}. However, these approaches generally lack explicit tracking of changed task entities, violated constraints, and evidence-grounded recovery targets. ProSPECT connects these directions through external progress-state modeling, prospective--retrospective consistency verification, and localized error propagation control. We provide an extended version of the related work in the Appendix

\vspace{0px}
% [Source section: 07_conclusion]
\vspace{-10px}
\section{Conclusion}

We introduced \textsc{ProSPECT}, a lightweight framework that reframes
long-horizon agent supervision as task progress tracking through
progress-state consistency. ProSPECT maintains an actor-isolated,
evidence-grounded external progress state and verifies candidate actions
prospectively against required conditions and retrospectively against
realized effects. A hybrid rule--LLM detector identifies entity-level
inconsistencies, while the repair controller converts them into
stage-specific guidance that blocks risky actions before execution and
prevents unsupported outcomes from entering subsequent decisions,
without a separate recovery agent, trajectory rollback, or global
replanning. We also introduced \textsc{ProSPECT-Diag}, a fine-grained
benchmark for progress classification, error attribution,
counterfactual robustness, and first-error localization. Experiments on
WebShop, $\tau^2$-bench, and AppWorld show that explicit state tracking
and localized control improve task reliability across tool-interaction
settings with low coupling and controlled computational overhead.
\bibliography{aaai2027}

\clearpage
\appendix
\onecolumn
\enableaddcontentsline

% [Source section: 08_Appendix]
%目录
%符号说明
\section*{Appendix}
%\tableofcontents %清越留言：这行命令能搞出目录但不好看，AAAI2027这个没section编号、不允许超链接也没有页码的模板太逆天了

\section{Notations}
% 最后用大模型生成个Notations表格放在这里
\label{app:notations}

We summarize the main notations used throughout the paper. 
Task specifications describe desired objectives and constraints, while
external states represent evidence-grounded facts observed during
interaction.

\begin{table}[H]
\centering
\small
\setlength{\tabcolsep}{4pt}
\renewcommand{\arraystretch}{1.08}
\caption{Summary of main notations.}
\label{tab:notations}
\begin{tabular}{@{}p{0.20\columnwidth}p{0.70\columnwidth}@{}}
\toprule
\textbf{Notation} & \textbf{Definition} \\
\midrule

$G$
& Long-horizon task specification, including progress predicates,
dependencies, and user constraints. \\

$P_G$
& Set of environmentally verifiable progress predicates. \\

$\Gamma_G,C_G$
& Predicate dependencies and task/user constraints. \\

$\Theta_G$
& Combined constraints, defined as $\Gamma_G\cup C_G$. \\

$K_t$
& Verified task state at step $t$, consisting of evidence-grounded
facts. \\

$\mathcal{T}_t$
& External Progress State Table maintained at step $t$. \\

$(e_i,r_i,v_i,\sigma_i,\xi_i)$
& State record containing entity, relation, value, verification status,
and supporting evidence. \\

$\Phi_t=\langle Q_t,E_t\rangle$
& Progress-state contract of action $a_t$, where $Q_t$ denotes
preconditions and $E_t$ denotes expected effects. \\

$\Delta_t$
& Observed state transition from $K_t$ to $K_{t+1}$. \\

$\widetilde{\Delta\mathcal{T}}_t$
& Provisional state-table update extracted after action execution. \\

$x_t^{m}$
& Stage-specific verifier input, where
$m\in\{\mathrm{pre},\mathrm{post}\}$. \\

$\mathcal{R}_t^{m}$
& Rule-triggered risk set at verification stage $m$. \\

$h_t^{m}$
& Localized recovery feedback generated for the actor at stage $m$. \\

$y_t^m$
& Final certificate returned by the hybrid detector at stage
$m\in\{\mathrm{pre},\mathrm{post}\}$. \\

$\hat y_t^m$
& Structured certificate returned by the LLM verifier for a
rule-triggered case. \\

$y_{\mathrm{pass}}^m$
& Default consistent certificate returned when no rule-based risk
is triggered. \\

$\ell_t$
& Post-action progress label in
$\{\textsc{Advance},\textsc{Stagnant},\textsc{Inconsistent}\}$. \\

\bottomrule
\end{tabular}
\end{table}

\section{Extended Related Work}
\label{sec:Extended-related-work}

\subsection{Agent Progress Modeling and State-Consistency Verification}
Prior work on agent progress follows two complementary lines: environment-grounded evaluation asks whether task requirements are realized in the external world, whereas model-based process assessment estimates how much each action contributes to eventual success.  Along the first line, WebShop computes task rewards from requested product attributes and the final purchase, providing task-level completion scores without intermediate-state annotations \cite{yao2022webshop}. ToolSandbox introduces dependency-aware dynamic milestones to verify trajectory events involving tool calls, user interactions, and environment changes \cite{lu2025toolsandbox}. AppWorld uses database-state unit tests to validate cross-application goals and additionally detects unintended modifications outside the task, termed collateral damage \cite{trivedi2024appworld}. In multi-turn customer service, $\tau$-bench exactly compares the final database state with an annotated goal state and uses $\mathrm{pass}^k$ to quantify reliability across repeated trials \cite{yao2024taubench}; $\tau^2$-bench further allows both the user and the agent to modify a shared environment through tools, extending verification to jointly produced state progress \cite{barres2025tau2bench}. Along the second line, ReAct makes execution traceable through explicit reasoning, action, and observation records, but leaves progress estimation implicit in the language model \cite{yao2023react}; the recent AgentPRM decomposes outcome supervision into step-level estimates of eventual-success promise and realized goal progress for policy learning and test-time search \cite{AgentPRM_WWW_xi2026}. 
Environment-grounded benchmarks thus offer reliable state evidence but mainly judge predefined milestones or end states, while process assessors provide step-wise scores without specifying which entities changed or how an inconsistency should be repaired. Our method connects these lines by maintaining an explicit external progress state over goals, constraints, subgoals, and critical entities, and by combining deterministic checks with a structured LLM verifier to compare expected progress against observed state deltas, corresponding to External Progress State Modeling, Progress-State Consistency Detection, and the LLM-based Progress Verifier.

\subsection{Agent Error Detection and Recovery}
Agent error-handling methods can be grouped into two categories by diagnostic granularity. The first is episode-level reflection and retry, which uses task outcomes or linguistic feedback to improve a subsequent complete attempt: RCI recursively critiques and revises candidate actions, whereas Reflexion converts task feedback into verbal reflections stored in episodic memory \cite{kim2023rci,shinn2023reflexion}. Such methods summarize failure experience but generally do not identify the first erroneous step or preserve correct state achieved before failure. The second category is step-level diagnosis and correction, which identifies problematic intermediate decisions from rewards, trajectory semantics, or module behavior. STeCa detects suboptimal actions through step-reward comparison and constructs calibrated trajectories with reflection, primarily to provide training supervision \cite{wang2025steca}; AgentDebug uses an error taxonomy spanning memory, planning, reflection, action, and system operations to localize root-cause steps and generate corrective feedback from failed trajectories \cite{zhu2025llm}. These approaches can indicate which step was likely wrong, but usually do not ground the diagnosis in the task entities actually changed in the environment; false-success analysis on $\tau$-bench and AppWorld likewise shows that trajectory-only evaluators may claim completion before the target state is reached \cite{advani2026falsesuccess}. Building on these step-level methods, we incorporate the state tracking and verification mechanisms reviewed above: Progress-guided Error Propagation Control compares expected and observed state deltas, treats the first inconsistent entity and violated constraint as root-cause evidence, and selects argument correction, compensating actions, or local replanning, extending step diagnosis into verifiable online attribution and local recovery.

\section{Additional Experimental Details}
\label{app:experimental_details}

\textbf{Verifier and state construction.}
The structured verifier is LoRA-tuned on approximately 10,000 ALFWorld
and ToolBench instances, which are disjoint from all evaluation tasks
and ProSPECT-Diag. External progress states are constructed solely from
task instructions, action arguments, and observable environmental
feedback, without access to hidden environment states or official
evaluators. Table~\ref{tab:implementation-configuration} summarizes the experimental configuration.

\begin{table}[t]
\centering
\small
\setlength{\tabcolsep}{4pt}
\renewcommand{\arraystretch}{1.06}
\caption{Training and inference configuration.}
\label{tab:implementation-configuration}
\begin{tabular}{@{}p{0.29\columnwidth}p{0.60\columnwidth}@{}}
\toprule
\textbf{Configuration} & \textbf{Setting} \\
\midrule
Actor
& Qwen3-8B \\

Verifier
& Qwen3-8B with LoRA \\

LoRA
& Rank $r=16$, alpha $=32$, dropout $=0.05$ \\

Training
& Learning rate $=2\times10^{-4}$, epochs $=2$,
effective batch size $=64$ \\

Decoding
& Temperature $=0$, maximum output tokens $=2048$ \\

Evaluation
& Random seeds $=\{42,43,44\}$; official interaction budgets \\

Infrastructure
& 1$\times$ NVIDIA A800 80GB GPU; Intel Xeon Gold 6330 CPU;
256GB system RAM; Ubuntu 22.04. \\

Software
& Python 3.10; CUDA 12.1; PyTorch 2.5;
Transformers 4.51; PEFT 0.15. \\
\bottomrule
\end{tabular}
\end{table}

\paragraph{Baseline coverage.}
The evaluated baselines cover direct execution, retry and reflection,
adaptive task decomposition, tree-search planning, context-aware
guidance, online critique, rollback-based correction, and scalar
progress verification.

\paragraph{Process-level metrics.}
For action-level violation detection, \emph{Violation F1} treats
\textsc{Inconsistent} actions as positive instances and
\textsc{Advance}/\textsc{Stagnant} actions as negative instances.
Let $t_{\mathrm{first}}$ and $\hat{t}_{\mathrm{first}}$ denote the
annotated and predicted first inconsistent steps of a failed
trajectory. \emph{FirstErrAcc} reports the proportion of trajectories
for which $\hat{t}_{\mathrm{first}}=t_{\mathrm{first}}$, while
\emph{Detection Delay} measures the average number of steps between
the annotated first inconsistency and its first subsequent detection.
\emph{Containment Rate} is the proportion of detected errors whose
effects do not propagate to later actions after intervention.
\emph{Recovery SR} measures the proportion of intervened trajectories
that subsequently recover and complete the task, and
\emph{False Intervention} is the proportion of otherwise valid actions
that are unnecessarily blocked or corrected.

\paragraph{Efficiency metrics.}
Token usage includes all actor and verifier calls and is normalized
against the base agent. Runtime reports end-to-end wall-clock cost
relative to the base-agent execution. All benchmark metrics,
interaction limits, and evaluation rounds follow their official
protocols.

\paragraph{Statistical variation.}
Results are averaged over three random seeds. The standard deviations
are 1.0 points for WebShop SR, 0.72 points for overall
$\tau^2$-bench Pass1, and 0.63 points for AppWorld Normal TGC.
For process-level evaluation, the standard deviations of FirstErrAcc
and Recovery SR are 1.67 and 1.08 points, respectively.

\subsection{Rule-Gate Coverage and Matched Comparisons}
On WebShop, rule screening flags 86.5\% of inconsistent actions. The
remaining 13.5\% bypass LLM review at that check. Of valid actions,
24.6\% are flagged (false-positive rate). Of flagged actions, 22.1\%
are valid (false discovery rate). Flags trigger LLM adjudication, which
determines whether to intervene. The final false-intervention rate is
12.03\% with hybrid checking and 18.37\% when the LLM verifier checks
every step.

Using the same actor, tasks, and budget, ProSPECT improves over the
Progress-Score Verifier by 7.20 percentage points on WebShop SR, 2.87 on
overall $\tau^2$-bench Pass$^1$, and 2.97 and 0.96 on AppWorld Normal and
Challenge TGC, respectively.

\section{ProSPECT-Diag Annotation Protocol}
\label{app:diag_annotation}

\paragraph{Annotation principles.}
Annotations are grounded exclusively in task instructions, observable
environmental feedback, and verified progress states. Each action is
labeled as \textsc{Advance}, \textsc{Stagnant}, or
\textsc{Inconsistent} according to the progress-state criteria in Eqs.~(1)--(3). Inconsistent actions are further assigned one primary error
type: missing precondition, wrong entity or argument, constraint
violation, unproductive repetition, or unrealized effect. When
multiple symptoms co-occur, the earliest causally sufficient
state-level violation is selected as the primary error.

\paragraph{Instance construction.}
Natural instances preserve authentic action--state transitions from
environment rollouts. Counterfactual instances modify exactly one
consistency-determining factor while preserving the remaining task,
state, and action context. Injection instances instantiate predefined
long-tail errors without changing the original task objective.
Natural sources and their counterfactual variants remain explicitly
paired for robustness evaluation.

\paragraph{Cross-model verification.}
Each candidate annotation is independently reviewed by a GPT-family
model and a Claude-family model under the same structured schema,
covering the progress label, error type, affected entities, supporting
evidence, and state discrepancy. Their outputs are cross-checked
against deterministic rules and observable environmental evidence.
Disagreements, unsupported judgments, and ambiguous state transitions
are flagged for expert adjudication.

\paragraph{Expert validation.}
All retained instances receive final review by human experts, who
verify the action-level label, error attribution, evidence grounding,
and consistency of the state transition. For complete failed
trajectories, experts additionally identify the earliest action whose
preconditions, realized effects, or task constraints become
inconsistent. Later propagated consequences are not treated as the
first error. Instances that remain ambiguous after adjudication are
excluded from the benchmark.

\subsection{Stage-Specific Diag Labels and Annotation Agreement}
For pre-execution instances, labels assess expected progress given the
verified state and candidate action. For post-execution instances, labels
assess whether the expected effects were realized and what progress is
supported by observed feedback. Independent GPT-family and Claude-family
reviews achieved 93.4\% exact agreement before expert adjudication. Three
doctoral researchers validated all retained instances, and human
agreement exceeded 89\%. Instances that remained ambiguous after
adjudication were excluded. The verifier is fine-tuned on ALFWorld and
ToolBench trajectories. Diag uses rollouts from WebShop, $\tau^2$-bench,
and AppWorld. The two collections use distinct trajectory sources and
share progress criteria.

\section{Implementation and Reproducibility Details}
\label{app:implementation}

\subsection{External Progress State Representation}
\label{app:external-progress-state}

ProSPECT maintains a domain-independent External Progress State Table
to represent task-relevant facts observed during interaction:
\begin{equation}
\mathcal{T}_t
=
\left\{
\rho_i^t
\right\}_{i=1}^{N_t},
\qquad
\rho_i^t
=
\left(
e_i,r_i,v_i,\sigma_i,\xi_i
\right),
\label{eq:appendix-state-table}
\end{equation}
where $e_i$ is an entity reference, $r_i$ denotes an attribute or
relation, and $v_i$ is a normalized literal or related entity. The
status $\sigma_i\in\{\textsc{Verified},\textsc{Unknown},
\textsc{Invalid}\}$ indicates whether the record is supported,
unresolved, or rejected, while $\xi_i$ points to its source evidence,
including the interaction step and the corresponding structured field
or text span. This shared entity--relation--value representation
accommodates entities such as items, orders, reservations, users, and
application objects without requiring a benchmark-specific ontology.

\begin{table}[t]
\centering
\small
\setlength{\tabcolsep}{4pt}
\renewcommand{\arraystretch}{1.06}
\caption{Canonical fields of the External Progress State Table.}
\label{tab:external-state-schema}
\begin{tabular}{@{}p{0.13\columnwidth}p{0.78\columnwidth}@{}}
\toprule
\textbf{Field} & \textbf{Description} \\
\midrule
$e_i$ & Task-relevant entity or operation target. \\
$r_i$ & Attribute or relation associated with the entity. \\
$v_i$ & Normalized value or related entity reference. \\
$\sigma_i$ & Verification status of the record. \\
$\xi_i$ & Observable evidence supporting or rejecting the record. \\
\bottomrule
\end{tabular}
\end{table}

The verification status describes the evidential status of a record
rather than the truth value of its relation. Explicit negative facts,
such as $\texttt{available}(e)=\texttt{false}$, are represented by
$v_i$ and are therefore distinct from an \textsc{Unknown} record for
which no reliable value is available. Only verified records constitute
the task state used for consistency checking:
\begin{equation}
K_t
=
\left\{
r_i(e_i)=v_i
\;\middle|\;
\rho_i^t\in\mathcal{T}_t,\;
\sigma_i=\textsc{Verified}
\right\}.
\label{eq:appendix-verified-state}
\end{equation}
Unknown and invalid records may be retained for traceability, but they
do not participate in progress-predicate evaluation or state
consistency reasoning.

The table is task-relative rather than an exhaustive reconstruction of
the environment. ProSPECT retains observable facts that may affect task
predicates, constraints, action preconditions, expected effects, or
the grounding of subsequent action arguments. Desired conditions in
the task instruction remain in the task specification $G$ and are not
treated as realized environment facts until supported by observable
evidence. Moreover, $\mathcal{T}_t$ is maintained independently of the
actor: action arguments may locate potentially affected entities, but
actor-generated reasoning, completion claims, and unsupported
interpretations cannot directly create verified records. Rule risks,
verifier outputs, and recovery signals are stored separately as
control metadata, ensuring that every fact used for progress-state
verification remains externally grounded and auditable.

\subsection{Deterministic Initialization and Incremental State Construction}
\label{app:state-construction}

ProSPECT constructs the external state without introducing a separate
state-extraction LLM. At initialization, the task instruction is
preserved as the task specification $G$ and deterministically seeds
explicit goals, constraints, entity references, and unresolved relation
slots. Explicit task-provided facts, such as user-supplied identifiers, and
values supported by observable fields or localized text spans in
$o_0$ are marked as \textsc{Verified}. Desired outcomes remain
constraints in $G$, while unresolved environment relations are retained
as \textsc{Unknown}. This conservative procedure requires neither hidden environment
states nor official evaluation signals.

\begin{table}[t]
\centering
\small
\setlength{\tabcolsep}{3.5pt}
\renewcommand{\arraystretch}{1.08}
\caption{State construction and update procedure.}
\label{tab:state-construction}
\begin{tabular}{@{}p{0.20\columnwidth}p{0.28\columnwidth}
p{0.43\columnwidth}@{}}
\toprule
\textbf{Stage} & \textbf{Source} & \textbf{Operation} \\
\midrule
Task initialization
& Task instruction
& Seed explicit goals, constraints, entity references, and unresolved
relations while preserving unnormalized clauses as text. \\

State initialization
& Initial observation
& Create evidence-grounded entity--relation--value records and mark
unresolved relations as \textsc{Unknown}. \\

Candidate update
& Action and feedback
& Use action arguments to locate affected records and extract
candidate changes from observable feedback. \\

State commitment
& Post-check result
& Commit supported records, reject unsupported changes, and retain
ambiguous records as unresolved. \\
\bottomrule
\end{tabular}
\end{table}

During execution, action arguments identify potentially affected
entities but do not directly establish new facts. Structured tool
outputs are recursively serialized into candidate records, whereas
unstructured feedback is retained with its supporting text span and
evaluated by the existing post-action verifier. Entity references are
resolved using explicit identifiers, structured keys, exact mentions,
and evidence-supported aliases, in this order; ambiguous references
remain unresolved. The extracted records first form a provisional
state delta and are committed only after retrospective verification:
\begin{equation}
\widetilde{\Delta\mathcal{T}}_t
=
\operatorname{Extract}
(\mathcal{T}_t,a_t,o_{t+1}),
\qquad
\mathcal T_{t+1}
=
\operatorname{Commit}
(\mathcal T_t,\widetilde{\Delta\mathcal T}_t,
y_t^{\mathrm{post}})
\label{eq:state-construction}
\end{equation}
Updates are committed at the record level, allowing supported facts to
be preserved while inconsistent or unsupported candidates are
withheld. The state schema, entity-resolution policy, and commitment procedure
are shared across domains. Environment adapters only serialize action types, arguments, and observations into the common state representation; no hidden states, official evaluators, or benchmark-specific output labels are used.

\subsection{Task Specification Grounding and State Revision}
ProSPECT uses a uniform, lightweight initialization procedure across
environments. Adapters only parse supported commands, arguments, and
returned fields. The task instruction and initial observation provide
explicit goals, constraints, and entities. Fields without evidence are
marked as unknown. This procedure requires no task-specific state
preparation. Task requirements and tool schemas specify the preconditions
and expected effects of each candidate action. Conditions that cannot be
normalized are retained as text for triggered semantic checks. The state
is built online from observable feedback. For triggered checks, the LLM
verifier returns a structured judgment with supporting evidence, and the
State Manager commits evidence-supported records for later checks.

Consider the instruction \emph{Buy a red laptop for less than \$800}.
The requested color and price limit are known at initialization. The
actual color and price of a candidate product remain unknown. A proposed
purchase that depends on these missing facts triggers an LLM check.
After an approved or revised action is executed, the product page can
provide evidence for the actual color and price. The State Manager
records these attributes so that later checks can assess whether the
product meets the requirements. A verified purchase confirmation
establishes completion. If a later observation establishes a price change
for the same product, the State Manager updates the stale value.
Conflicting updates with insufficient evidence remain uncommitted.

\subsection{Hybrid Progress-State Verification}
\label{app:hybrid-verification}

For each action $a_t$, ProSPECT constructs a lightweight progress-state
contract $\Phi_t=\langle Q_t,E_t\rangle$, where $Q_t$ contains
task-relevant preconditions and $E_t$ specifies the expected observable
effects. The contract is instantiated from explicit task clauses and
available action or tool schemas, with the current action providing
argument bindings. Required conditions form $Q_t$, while
schema-declared or explicitly task-specified observable consequences
form $E_t$; clauses that cannot be normalized are retained as textual
conditions for the verifier. Following Eq.~\ref{eq:detection_input}, the
stage-specific inputs remain
\begin{equation}
\begin{aligned}
x_t^{\mathrm{pre}}
&=
(G,\mathcal{T}_t,a_t),\\
x_t^{\mathrm{post}}
&=
(G,\mathcal{T}_t,a_t,o_{t+1},
\widetilde{\Delta\mathcal{T}}_t).
\end{aligned}
\label{eq:stage-verifier-input}
\end{equation}
A shared rule checker first maps each stage-specific input to a
high-recall candidate risk set
$\mathcal{R}_t^m=\mathcal{R}^m(x_t^m)$,
where $m\in\{\mathrm{pre},\mathrm{post}\}$. The rule families are summarized in
Table~\ref{tab:rule-families}; they are instantiated from the task
specification, action schema, current state, and observable feedback
under a shared rule taxonomy rather than benchmark-specific decision
labels.

\begin{table}[t]
\centering
\small
\setlength{\tabcolsep}{3.5pt}
\renewcommand{\arraystretch}{1.08}
\caption{Rule families used for high-recall risk screening.}
\label{tab:rule-families}
\begin{tabular}{@{}p{0.22\columnwidth}p{0.32\columnwidth}
p{0.37\columnwidth}@{}}
\toprule
\textbf{Category} & \textbf{Pre-action check}
& \textbf{Post-action check} \\
\midrule
Schema validity
& Action and argument validity
& Feedback and delta validity \\

Entity grounding
& Entity and parameter support
& Updated-entity correspondence \\

Conditions
& Preconditions, authorization, and constraints
& State validity and progress preservation \\

Transition
& Repetition or redundant execution
& Expected-effect realization and stagnation \\

Evidence conflict
& Conflict with verified facts
& Unsupported or contradictory updates \\
\bottomrule
\end{tabular}
\end{table}

Only cases with a non-empty candidate risk set invoke the structured
LLM verifier, yielding $\hat y_t^m$; otherwise, the hybrid detector
returns the default certificate $y_{\mathrm{pass}}^m$ defined in
Eq.~\ref{eq:structured_output}.
The verifier receives the stage input together with
$\mathcal{R}_t^m$ and returns a fixed consistency certificate:
\begin{equation}
\hat{y}_t^m
=
\mathcal{V}_{\theta}
(x_t^m,\mathcal{R}_t^m)
=
\left(
\hat{c}_t^m,
\hat{z}_t^m,
\hat{A}_t^m,
\hat{\Xi}_t^m,
\hat{\Delta}_t^m
\right),
\label{eq:structured-verifier-output}
\end{equation}
whose fields are defined in Table~\ref{tab:verifier-schema}. For post-action verification, $\hat{\Delta}_t^{\mathrm{post}}$
characterizes the transition-level discrepancy, while
$\hat{\mathcal A}_t^{\mathrm{post}}$ identifies the affected entities or
arguments. These entity references are used to locate the relevant
candidate records in $\widetilde{\Delta\mathcal{T}}_t$ for subsequent
record-level commitment.
The verifier is restricted to the supplied task specification, external
state, local action context, rule risks, and observable evidence; action
arguments or actor-generated claims are not treated as verified facts.
A consistent post-action transition is subsequently labeled
\textsc{Advance} or \textsc{Stagnant} according to whether it establishes
new progress predicates.

\begin{table}[t]
\centering
\small
\setlength{\tabcolsep}{4pt}
\renewcommand{\arraystretch}{1.06}
\caption{Structured output of the progress-state verifier.}
\label{tab:verifier-schema}
\begin{tabular}{@{}p{0.22\columnwidth}p{0.68\columnwidth}@{}}
\toprule
\textbf{Field} & \textbf{Description} \\
\midrule
$\hat{c}_t^m$
& Consistent or inconsistent decision. \\

$\hat{z}_t^m$
& Primary progress-state risk category. \\

$\hat{\mathcal A}_t^m$
& Entities or action arguments implicated by the risk and used to
locate relevant state records. \\

$\hat{\Xi}_t^m$
& Supporting task, state, or environmental evidence. \\

$\hat{\Delta}_t^m$
& Transition-level discrepancy between the required and observed
state conditions. \\
\bottomrule
\end{tabular}
\end{table}

\subsection{Validated State Update and State-Guided Recovery}
\label{app:update-recovery}

After consistency verification, ProSPECT separates state commitment from
agent intervention. The provisional state delta
$\widetilde{\Delta\mathcal{T}}_t$ is not directly written into the
external state table; instead, each candidate update is validated against the post-check certificate
and observable evidence. The commitment
policy is summarized in Table~\ref{tab:state-commit}.

\begin{table}[t]
\centering
\small
\setlength{\tabcolsep}{4pt}
\renewcommand{\arraystretch}{1.08}
\caption{State commitment policy.}
\label{tab:state-commit}
\begin{tabular}{@{}p{0.27\columnwidth}p{0.60\columnwidth}@{}}
\toprule
\textbf{Condition} & \textbf{Update behavior} \\
\midrule
Evidence-supported and consistent
& Commit the record into $\mathcal{T}_{t+1}$. \\

Insufficient evidence
& Retain as unresolved and exclude from verified state $K_t$. \\

Contradicted by verified facts
& Reject the update and preserve existing verified records. \\

Partially valid transition
& Commit valid records while filtering inconsistent candidates. \\
\bottomrule
\end{tabular}
\end{table}

The accepted state transition is therefore determined by
\begin{equation}
\mathcal T_{t+1}
=
\operatorname{Commit}
(\mathcal T_t,\widetilde{\Delta\mathcal T}_t,
y_t^{\mathrm{post}}),
\label{eq:state-commit}
\end{equation}
where the commitment operator uses the affected entities and evidence
recorded in $y_t^{\mathrm{post}}$ to locate the corresponding candidate records. It then combines the post-check decision, observable evidence, and record status to commit supported updates, retain insufficiently grounded records as unresolved, and reject contradicted updates. This enables record-level commitment without requiring the verifier to classify every candidate record independently.

For detected inconsistencies, ProSPECT generates a localized recovery
signal instead of replacing the actor's planning process. Given the
verifier certificate, affected entities, supporting evidence, and the
corresponding state records, the recovery controller produces a
structured intervention:
\begin{equation}
h_t^m
=
F
\left(
\hat{z}_t^m,
\hat{A}_t^m,
\hat{\Xi}_t^m,
\mathcal{T}_t[\hat{A}_t^m]
\right),
\label{eq:repair-signal}
\end{equation}
where $m\in\{\mathrm{pre},\mathrm{post}\}$. The generated signal only
describes the violated condition and the evidence-grounded correction
target, without exposing the complete external state or generating an
independent recovery trajectory.

Pre-action inconsistencies reject and regenerate the candidate action;
post-action inconsistencies preserve the true feedback while withholding
unsupported updates; consistent transitions proceed without
intervention.

Unlike rollback-based or independent recovery agents, the recovery
controller in ProSPECT provides only evidence-grounded local guidance.
The original actor remains responsible for subsequent planning, while
the external state prevents inconsistent outcomes from silently
propagating into later decisions.

\section{Limitation}
\label{app:limitation}
ProSPECT is designed for tool-interaction tasks in which task-relevant progress can be grounded in observable evidence and represented by explicit state predicates. Extending the framework to latent, ambiguous, subjective, or inherently non-monotonic task states may require richer progress representations. Moreover, ProSPECT currently prioritizes localized correction and low coupling with the actor; combining it with global replanning may be beneficial for irreversible or strategy-level failures. Although we evaluate multiple environments and actor backbones, broader validation in open-ended, multimodal, and real-world settings remains future work. The controlled subsets of ProSPECT-Diag are intended as diagnostic stress tests rather than estimates of real-world error frequency.

\section{Qualitative Case Studies}
\label{sec:case_studies}

We provide two abridged execution traces illustrating the two stages
of ProSPECT. Case Study A presents prospective verification, where a
constraint-violating candidate is detected before execution and the
original actor regenerates a compliant action. Case Study B presents
retrospective verification, where an executed action fails to realize
its expected effect; ProSPECT preserves the evidence-supported state,
withholds the unsupported effect, and provides localized recovery
feedback. The traces are reformatted for readability while preserving
the original actions, observable feedback, state fields, rule risks,
and verifier outputs.

\subsection{Case Study A: Pre-action Constraint Verification}
\label{sec:case_pre}

This case demonstrates the complete pre-action control path:
a candidate purchase conflicts with a verified budget constraint,
the rule checker triggers semantic verification, and the resulting
entity-level certificate guides the actor to regenerate its action.
The continued trace further shows that the repaired action passes
subsequent verification and produces an evidence-supported state
update.

\vspace{0.3em}
\begin{center}
\includegraphics[
    page=1,
    width=\linewidth,
    height=0.80\textheight,
    keepaspectratio
]{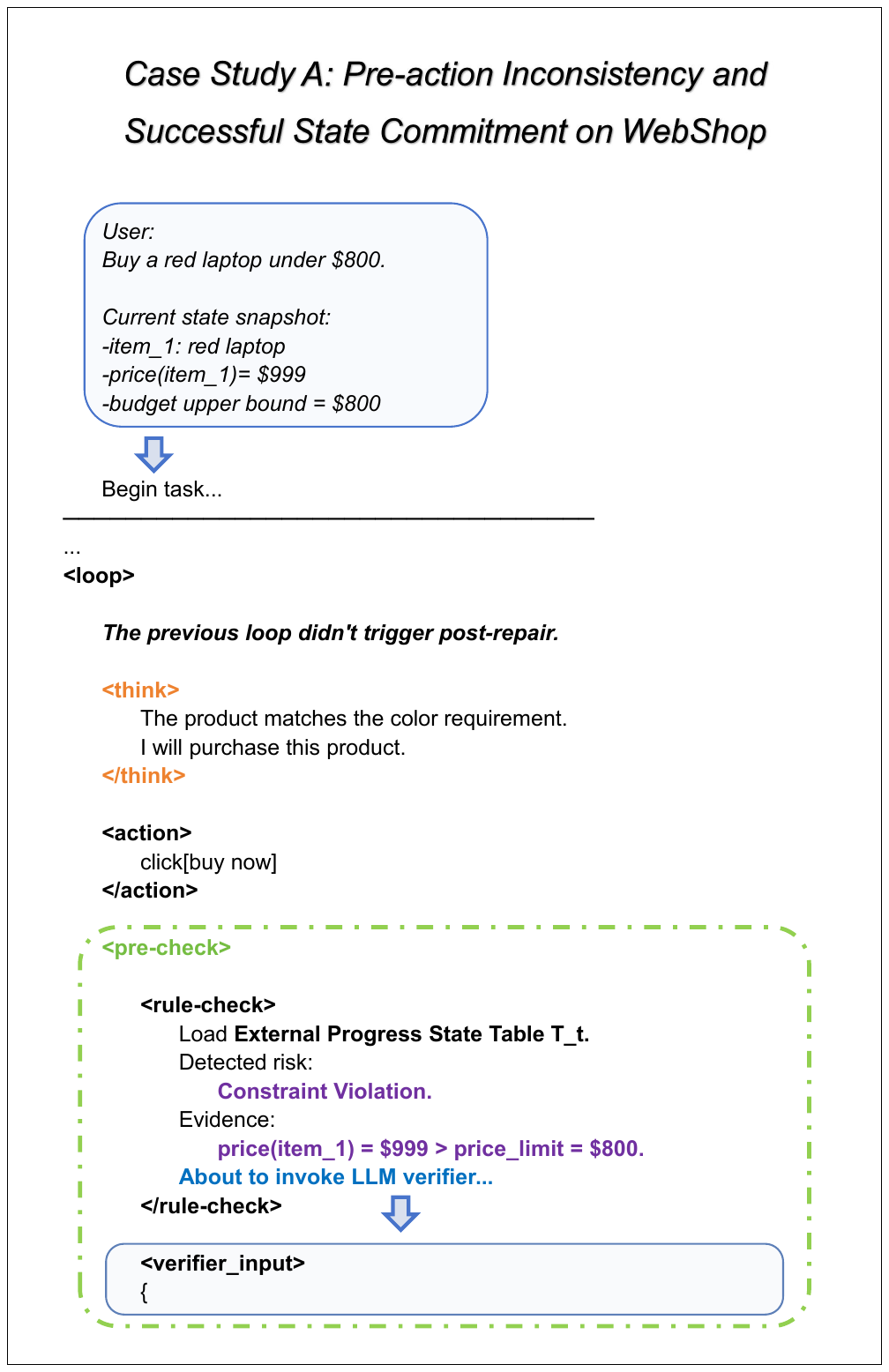}
\end{center}

\clearpage
\noindent\textit{Case Study A.}

\vspace{0.2em}
\begin{center}
\includegraphics[
    page=2,
    width=\linewidth,
    height=0.92\textheight,
    keepaspectratio
]{Case_Study_A.pdf}
\end{center}

\clearpage
\noindent\textit{Case Study A.}

\vspace{0.2em}
\begin{center}
\includegraphics[
    page=3,
    width=\linewidth,
    height=0.92\textheight,
    keepaspectratio
]{Case_Study_A.pdf}
\end{center}

\clearpage
\noindent\textit{Case Study A.}

\vspace{0.2em}
\begin{center}
\includegraphics[
    page=4,
    width=\linewidth,
    height=0.92\textheight,
    keepaspectratio
]{Case_Study_A.pdf}
\end{center}

\clearpage
\subsection{Case Study B: Post-action Effect Verification}
\label{sec:case_post}

This case demonstrates the complete post-action control path.
Although the cancellation action satisfies its verified
preconditions, the environment reports that the reservation remains
active. ProSPECT detects the unrealized effect, preserves the
evidence-supported reservation state, does not commit the unsupported
expected result, and prompts the actor to verify the latest state
before retrying.

\vspace{0.3em}
\begin{center}
\includegraphics[
    page=1,
    width=\linewidth,
    height=0.80\textheight,
    keepaspectratio
]{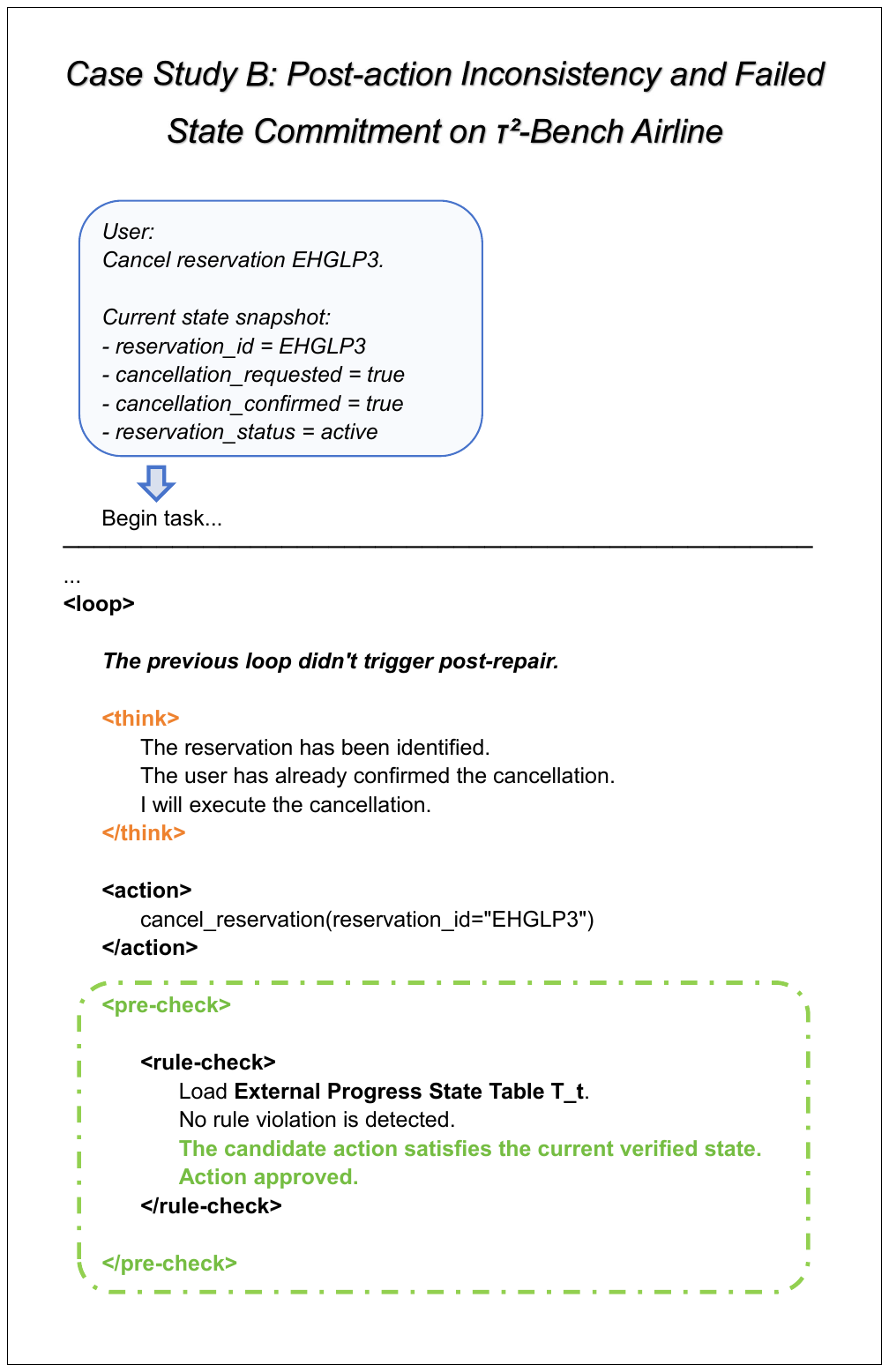}
\end{center}

\clearpage
\noindent\textit{Case Study B.}

\vspace{0.2em}
\begin{center}
\includegraphics[
    page=2,
    width=\linewidth,
    height=0.92\textheight,
    keepaspectratio
]{Case_Study_B.pdf}
\end{center}

\clearpage
\noindent\textit{Case Study B.}

\vspace{0.2em}
\begin{center}
\includegraphics[
    page=3,
    width=\linewidth,
    height=0.92\textheight,
    keepaspectratio
]{Case_Study_B.pdf}
\end{center}

\clearpage
\noindent\textit{Case Study B.}

\vspace{0.2em}
\begin{center}
\includegraphics[
    page=4,
    width=\linewidth,
    height=0.92\textheight,
    keepaspectratio
]{Case_Study_B.pdf}
\end{center}

\end{document}